\documentclass[journal,twoside,web]{ieeecolor}
\usepackage{generic}
\usepackage{cite}
\usepackage{amsmath,amssymb,amsfonts}
\usepackage{graphicx}
\usepackage{textcomp}
\usepackage{booktabs}
\usepackage{microtype}
\let\labelindent\relax
\usepackage{enumitem}
\usepackage{adjustbox}
\usepackage{hyperref}
\hypersetup{hidelinks}
\setlist{nosep, leftmargin=14pt}
\providecommand{\refname}{References}
\usepackage{etoolbox}
\patchcmd{\thebibliography}{plus pt}{plus 1pt}{}{}
\begin{document}
\title{MIMIR: Self-Supervised Whole-Slide Image Registration in Foundation-Model Feature Space}
\author{Roman Kinakh, Irene Felipe, Francisco X. Real, Dariusz Lachowski, and Arrate Muñoz-Barrutia, \IEEEmembership{Fellow,~IEEE}
\thanks{This work is partially funded by the Ministerio de Ciencia, Innovación y Universidades, Agencia Estatal de Investigación, MCIN/AEI/10.13039/501100011033/, under grants PID2023-152631OB-I00 and AIA2025-164165-C41, co-financed by European Regional Development Fund (ERDF), ``A way of making Europe'', and in part by grant PID2021-128125OB-I00 from the Ministerio de Ciencia, Innovación y Universidades (MCIU, Madrid, Spain) to F. X. Real. R. Kinakh is supported under UC3M PIPF ``Inteligencia Artificial, CONVOCATORIA 2024/D/DE/TD/1'' PhD fellowship. (Corresponding author: Arrate Muñoz-Barrutia.)}
\thanks{This work involved animals in its research. Approval of all ethical and experimental procedures and protocols was granted by the Institutional Animal Care and Use Committee and the Ethics Committee for Research and Animal Welfare of the Instituto de Salud Carlos III (CBA-23\_2020\_v2) and by the Comunidad Autónoma de Madrid (ES280790000186), and the procedures were performed in line with the European Union guidelines. The human images come from public, de-identified datasets.}
\thanks{R. Kinakh, D. Lachowski, and A. Muñoz-Barrutia are with the Department of Neuroscience and Biomedical Sciences, Universidad Carlos III de Madrid, Getafe, Madrid, Spain (e-mail: rkinakh@ing.uc3m.es; dlachows@ing.uc3m.es; mamunozb@ing.uc3m.es).
A. Muñoz-Barrutia is also with the Instituto de Investigación Sanitaria Gregorio Marañón, Madrid, Spain.}
\thanks{I. Felipe and F. X. Real are with the Epithelial Carcinogenesis Group, Spanish National Cancer Research Center (CNIO), Madrid, Spain, and Centro de Investigación Biomédica en Red de Cáncer (CIBERONC), Madrid, Spain (e-mail: ifelipe@cnio.es; freal@cnio.es). F. X. Real is also with the Departamento de Medicina i Ciències de la Vida, Universitat Pompeu Fabra, Barcelona, Spain.}
\thanks{\urlstyle{same}Inference code, pretrained models, and evaluation scripts are available at \url{https://github.com/brumomento/MIMIR}.}}

\IEEEaftertitletext{\nointerlineskip\hbox to \textwidth{\hss\raisebox{15pt}[0pt][0pt]{\parbox{\textwidth}{\centering\small\itshape
This work has been submitted to the IEEE for possible publication. Copyright may be transferred without notice, after which this version may no longer be accessible.}}\hss}\nointerlineskip}

\maketitle
\thispagestyle{headings} 

\begin{abstract}
MIMIR (Multiple Instance Microscopy Image Registration) registers whole-slide images in the feature space of a frozen pathology foundation model (UNI). Clone-warp-re-embed (CWR) generates training pairs with known deformations from single slides, requiring neither serial sections nor landmark annotations.
Trained on 843 hematoxylin and eosin slides, MIMIR lowers the mean target registration error on the Kartasalo prostate stack from 27.3\,\textmu m after affine pre-registration to 13.6\,\textmu m, and without its stack prior the accumulated error from 323 to 107\,\textmu m. Across three stacks, it changes the local tissue shape by only 2.2--3.7\% per link, against 15.5--23.0\% for VALIS, and folds no section. The stack prior lowers the prostate stack anisotropy from 1.57 to 1.16 and raises the accumulated error to 189\,\textmu m. Pairwise metrics favor VALIS, yet in the planes perpendicular to the sections it straightens oblique structures into columns, while MIMIR keeps them more coherent.
Reconstructing 260 prostate sections on one GPU took 89 minutes, including 5 for MIMIR and 62 for image loading and feature extraction. Downstream tissue analysis can reuse some of these features. On the Automatic Non-rigid Histological Image Registration (ANHIR) challenge, MIMIR improves alignment in 223 of 230 cross-stain pairs without challenge-specific training or checkpoint selection. Median relative landmark error falls from 0.0032 after pre-registration to 0.0024 and reaches 0.0022 after fine-tuning on public cross-stain sections. These results show that a model trained on single slides can use frozen foundation-model features to reconstruct tissue in 3-D and align differently stained sections.
\end{abstract}


\section{Introduction}
\label{sec:intro}
\IEEEPARstart{T}{issue} is three-dimensional, but pathology looks at it in thin sections. Glands and vessels branch and connect across sections, and no single section shows how they do so~\cite{liu2021harnessing}. Reconstructing the tissue in 3-D has revealed how cancer precursors spread through the pancreas~\cite{kiemen2022coda} and how colorectal tumors are organized~\cite{lin2023crc3d}, and 3-D pathology predicts patient risk better than 2-D slides do~\cite{song2024tripath}.

Serial sectioning is the most accessible route to 3-D pathology. It keeps the standard workflow at cellular resolution and reconstructs the block from consecutive sections, whose registration is the core of the approach~\cite{pichat2018survey,kiemen2022coda}. Cutting and mounting deform every section in its own way, and registration has to undo these deformations without adding new ones. The difficulty is that the anatomy itself changes between sections, and a method that makes neighbors as alike as possible can straighten oblique structures into columns along the stack, the so-called banana effect~\cite{malandain2004}. The usual metrics cannot detect this failure, since neighbor similarity is highest when two sections look identical and a few landmarks per pair say nothing about the tissue between them~\cite{rohlfing2012}. Errors also compound along the stack, as a volume chains hundreds of pairwise maps~\cite{kartasalo2018}.

Computational pathology has meanwhile moved to foundation models (FMs), in which a large frozen encoder embeds every tile of a slide~\cite{chen2024uni,vorontsov2024virchow,xu2024gigapath} and downstream tasks are learned on the embeddings, typically with multiple instance learning (MIL)~\cite{ilse2018attention,lu2021clam}. We ask whether registration can work in the same way and present MIMIR (Multiple Instance Microscopy Image Registration), a registration head on top of a frozen pathology FM (UNI~\cite{chen2024uni}). MIMIR represents each section as an unordered bag of position-tagged tile tokens and turns the matches between two bags into a smooth B-spline deformation of the whole slide. As in MIL, a section is a bag of instances, but the supervision is dense and comes from known synthetic displacements. Since the FM can embed any tile, we warp a single slide with a known field and embed it again. This recipe, clone-warp-re-embed (CWR), needs no section pairs and no images of the test data. Frozen FM features and synthetic supervision have each been used before (Section~\ref{sec:related}), and we combine them in a registration head that is trained once, without image pairs, in the token space of a pathology FM.

We validate MIMIR on 3-D reconstruction of serial section stacks, at about 20\,s per section on one graphics processing unit (GPU). When the links (sections) are chained into a volume, a stack shape prior, solved in closed form, bounds the shape change that accumulates along the stack at the cost of some drift. We complement the pairwise metrics with deformation measures and cuts through the volume, and we show that the pairwise metrics can favor a reconstruction that straightens oblique structures. Finally, MIMIR transfers zero-shot to cross-stain registration on the Automatic Non-rigid Histological Image Registration (ANHIR) challenge~\cite{borovec2020anhir}, and a short mutual-information fine-tune on public cross-stain sections improves this transfer further.

\section{Related work}
\label{sec:related}
\textbf{3-D reconstruction from serial sections.} Most reconstructions register each section to its neighbor and chain the maps to a reference section~\cite{pichat2018survey}. To limit the banana effect and the accumulation of errors, reference-free methods smooth the transformations along the stack~\cite{gaffling2015,casero2017diffusion} or register all sections jointly with an in-plane regularizer on each section's deformation~\cite{wirtz2004superfast,feuerstein2011reconstruction,saalfeld2012}. ELD learns anchor landmarks on the stack itself and warps the sections with thin-plate splines~\cite{ekvall2024eld}. In a benchmark of such pipelines, the best ones were tuned to the data~\cite{kartasalo2018}, and 3-D pathology studies rely on similar pipelines~\cite{kiemen2022coda,lin2023crc3d} or on VALIS~\cite{gatenbee2023valis}. Our stack prior also combines consistency with the measured links along $z$ and an in-plane penalty, but it penalizes the curvature of each section's accumulated non-affine displacement~\cite{fischer2003curvature}, which leaves uniform stretch and drift corrections free and has an exact closed-form solution. It resembles composing pairwise fields with a hand-tuned decay in depth and spatial frequency~\cite{popovych2024petascale}, but follows from an objective and does not dampen affine trends.

\textbf{Registration of whole-slide images.} The ANHIR~\cite{borovec2020anhir} and ACROBAT (Automatic Registration of Breast Cancer Tissue)~\cite{weitz2024acrobat} challenges benchmark cross-stain registration. Their leading methods follow a robust initial alignment with iterative non-rigid registration~\cite{lotz2019mevis,venet2021,wodzinski2021multistep}, and VALIS combines feature matching with optical flow~\cite{gatenbee2023valis}. Pretrained deep features also match keypoints across stains~\cite{awan2023}, and RegWSI, which won ACROBAT 2023, aligns the slides with pretrained keypoint matchers before optimizing each pair by intensity~\cite{wodzinski2024regwsi}. Learned deformable methods are trained without labels but on image pairs of the target domain~\cite{wodzinski2021deephistreg,wei2025ikcg}.

\textbf{Learning-based registration.} Unsupervised networks maximize image similarity under a smoothness penalty~\cite{balakrishnan2019voxelmorph,chen2022transmorph}, whereas supervised networks regress known synthetic deformations, and SynthMorph synthesizes the images too~\cite{hoffmann2022synthmorph}. CWR is also supervised with synthetic fields, but it applies them to real slides and re-embeds the warped tissue with a frozen FM. Our matching transformer follows learned feature matchers~\cite{sarlin2020superglue,sun2021loftr}. The closest work to MIMIR is RoMa, a dense matcher on frozen DINOv2 features trained on natural-image pairs~\cite{edstedt2024roma}, which SPOmiAlign applies zero-shot to tissue sections before fitting affine and B-spline transforms to its matches~\cite{spomialign2026}. In medical imaging, DINO-Reg uses frozen features as the similarity of a per-pair optimization~\cite{song2024dinoreg} and foundation models for registration are emerging~\cite{tian2024unigradicon}. MIMIR instead learns to turn pathology-FM tile tokens directly into a bounded, smooth deformation of the whole slide, without per-pair optimization.

\section{Materials and Methods}
\label{sec:method}

\begin{figure*}[t] \centering \includegraphics[width=\textwidth]{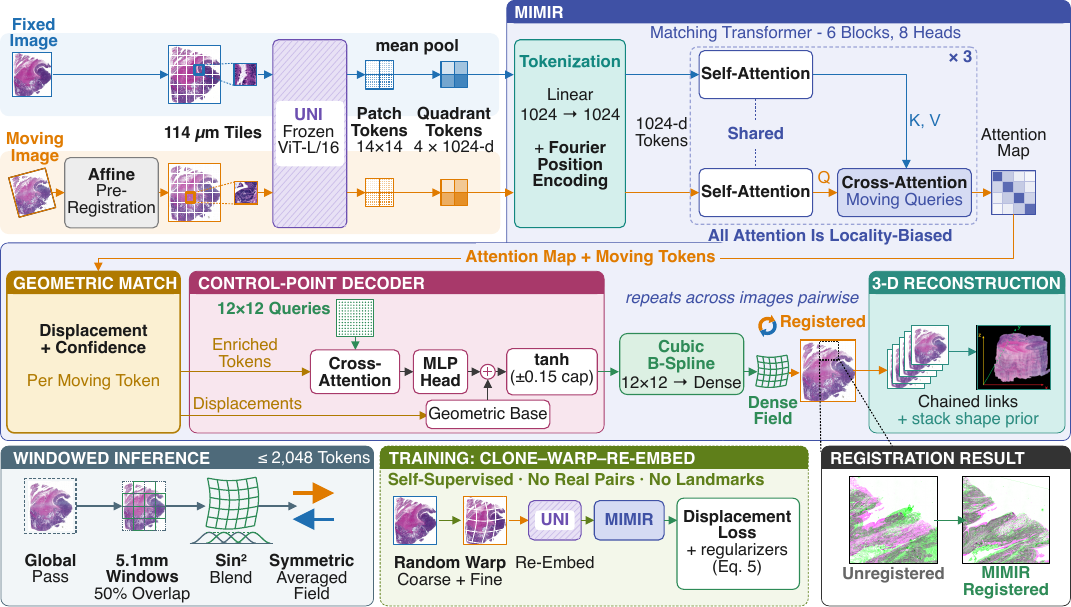}
\caption{Overview of MIMIR. \emph{Top}, registration of two sections, from the bounded affine pre-registration and the tiling and UNI embedding of both slides to the matching transformer and the control-point decoder that outputs a $12\times12$ B-spline deformation, and the 3-D reconstruction, which repeats the registration for every pair of neighboring sections, chains the links, and applies the stack shape prior. \emph{Bottom}, windowed inference with a global pass and overlapping 5.1\,mm windows, training by clone-warp-re-embed (CWR), and CRC1 sections 019 and 024 after registration (fixed section in magenta, moving section in green, aligned tissue dark).}
\label{fig:pipeline} \end{figure*}

\subsection{Datasets}
\label{subsec:datasets}
Table~\ref{tab:data} lists the data. We train on 843 hematoxylin and eosin (H\&E) slides from five sources, each read at its pyramid level closest to 0.5\,\textmu m/px, and hold out 54 for synthetic validation, 22 from SurGen and 32 from The Cancer Genome Atlas (TCGA), all from patients not used in training. All training sources are public except for the in-house slides of mouse pancreas from the Spanish National Cancer Research Center (CNIO). Our validation set, used for design decisions and checkpoint selection, is CRC1, 22 H\&E sections of a human colorectal cancer block~\cite{lin2023crc3d}. It keeps about every fifth section of the block, so its neighbors lie about 25\,\textmu m apart. HyReCo serves the cross-stain fine-tune (Section~\ref{subsec:finetune}).

No test image was used for training or checkpoint selection, and all validation and test data are public. The Kartasalo stacks~\cite{kartasalo2018} are H\&E stacks of a mouse prostate (260 sections) and a mouse liver (47 sections), cut at 5\,\textmu m. Each pair of adjacent prostate sections has four bisected nuclei marked as landmarks, and every liver section has four laser-drilled holes. We use observer~1, as in the published tables. ANHIR~\cite{borovec2020anhir} provides 230 cross-stain pairs from eight tissues with public landmarks (the challenge's training split), and the landmarks of the other 251 pairs are hidden. At the largest released scale, which we use, most tiles are upsampled for UNI.

\begin{table}[t]
\centering\small
\caption{Datasets. Training uses single slides only.}
\label{tab:data}
\setlength{\tabcolsep}{3.5pt}
\begin{adjustbox}{max width=\columnwidth,center}
\begin{tabular}{@{}lrrll@{}}
\toprule
Dataset & Size & \textmu m/px & Species, tissue & Stain \\
\midrule
\multicolumn{5}{@{}l}{\emph{Training + synthetic validation}} \\
SurGen~\cite{myles2025surgen}   & 277+22 & 0.445 & human colorectal  & H\&E \\
GTEx~\cite{gtex2020}            & 299        & 0.494 & human pancreas    & H\&E \\
TCGA~\cite{weinstein2013tcga}   & 160+32 & 0.16--0.50 & human, 32 cancer types & H\&E \\
CNIO (in-house)                 & 69         & 0.172 & mouse pancreas    & H\&E \\
VISTACT~\cite{perez2025vistact} & 38         & 0.502 & mouse heart, lung & H\&E \\
\midrule
\multicolumn{5}{@{}l}{\emph{Cross-stain fine-tuning (serial sections, training + validation)}} \\
HyReCo~\cite{lotz2023hyreco}    & 35+10      & 0.24 & human tongue      & H\&E, IHC \\
\midrule
\multicolumn{5}{@{}l}{\emph{Validation (serial sections)}} \\
CRC1~\cite{lin2023crc3d}        & 22         & 0.325 & human colorectal  & H\&E \\
\midrule
\multicolumn{5}{@{}l}{\emph{Test}} \\
Kartasalo~\cite{kartasalo2018}  & 260        & 0.46 & mouse prostate    & H\&E \\
                                & 47         & 0.46 & mouse liver       & H\&E \\
ANHIR~\cite{borovec2020anhir}   & 230$^\dagger$ & 0.35--2.29 & 8 tissues      & mixed$^\dagger$ \\
\bottomrule
\end{tabular}
\end{adjustbox}

\vspace{2pt}
{\raggedright\footnotesize Size counts slides, sections, or (for ANHIR) pairs, and $a\,+\,b$ gives training and synthetic validation. TCGA has 6 diagnostic slides per project, HyReCo 7 training and 2 validation blocks, and VISTACT covers fetal heart and lung. \textmu m/px is the pixel size at which we read the training slides and the scan or release resolution of the other datasets. GTEx stands for the Genotype-Tissue Expression project and IHC for immunohistochemistry. $^\dagger$Differently stained neighboring sections.\par}
\end{table}

\subsection{MIMIR}
\label{subsec:mimir}
MIMIR registers two sections in the four steps of Fig.~\ref{fig:pipeline}, and Table~\ref{tab:impl} lists all settings.

\textbf{Pre-registration.} MIMIR refines a bounded affine pre-registration, which we compute on 1024-px renders of the two sections. We align the tissue centroids and search all translations and rotations for the best normalized gradient field (NGF) similarity~\cite{haber2006ngf}. NGF ignores the sign of the gradients, which makes it robust to contrast reversals between stains. We then add an isotropic scale ($\pm$8\%) and an area-preserving stretch ($\leq$7\%), whose bounds keep the map within physical cutting distortion.

\textbf{Tokenization.} We cut the fixed section into 114\,\textmu m tiles and resample the moving section through the pre-registration onto the same tiles, so its tokens are computed per pair and direction. UNI embeds each tile, and we mean-pool its patch tokens over the four quadrants of the tile. This gives four 1024-d tokens per tile, at a pitch of 57\,\textmu m. A token is its projected feature plus a Fourier encoding~\cite{tancik2020fourier} of its position, which we normalize to $[-1,1]^2$ over the field of view (FOV), with the same scale on both axes.

\textbf{Matching transformer.} As in learned feature matchers~\cite{sarlin2020superglue,sun2021loftr}, a transformer alternates self-attention within each section, with weights shared between the sections, and cross-attention from moving to fixed tokens, three times each. After pre-registration, matching tokens lie close together, so every attention logit carries a locality bias,
\begin{equation}
\ell_{ij} = \mathbf{q}_i^{\top}\mathbf{k}_j/\sqrt{d_h} - \alpha\,\lVert x_i - y_j\rVert^2,
\end{equation}
where $x_i$ and $y_j$ are the positions of the query and key tokens and $d_h$ is the head dimension. The last cross-attention, averaged over its heads, is the attention map $P$, from which the geometric match gives every moving token a displacement and a confidence,
\begin{equation}
d_i = \textstyle\sum_j P_{ij}\, y_j - x_i, \qquad c_i = \max_j P_{ij}.
\end{equation}

\textbf{Control-point decoder.} Control-point queries on a $12\times12$ grid $p_k$ attend, with the same locality bias, to the moving tokens enriched with $(d_i, c_i)$. The displacement of a control point is a geometric base, the locality-weighted average of the matches, plus a residual from a multilayer perceptron (MLP head), bounded by $\delta$,
\begin{equation}
\theta_k = \delta \tanh\!\big((\textstyle\sum_i w_{ki} d_i + \mathrm{MLP}(h_k))/\delta\big),
\end{equation}
where $w_{ki} = \mathrm{softmax}_i(-\alpha\lVert p_k - x_i\rVert^2)$, $h_k$ is the decoded query, and the output layer of the MLP starts at zero. A cubic B-spline~\cite{rueckert1999ffd} turns the control grid into a dense field $u(x) = \sum_k \beta(x - p_k)\,\theta_k$, which is smooth by construction. Since $\alpha$ and $\delta$ act in FOV units, their physical scale grows with the FOV (in a 5.1\,mm window, $\delta$ allows 0.38\,mm).

\textbf{Windowed inference.} A FOV holds at most 2048 tokens (512 tiles), far fewer than a slide contains. A global pass samples 512 tiles over the whole tissue, and a local pass covers the tissue with 5.1\,mm windows at 50\% overlap, with the same model and tokens. We blend the window fields with normalized $\sin^2$ weights, and the blend replaces the global field wherever a window reaches, which leaves the global field only in sparse tissue without windows, where the switch can be discontinuous.

We register each pair in both directions, $\varphi_{m\to f} = (\mathrm{id} + u)\circ A$, where $A$ is the pre-registration, and $\varphi_{f\to m} = (\mathrm{id} + u')\circ A^{-1}$. We average the first with the inverse of the second, $\varphi_{f\to m}^{-1} = A\circ(\mathrm{id} + u')^{-1}$, into the symmetric averaged field
\begin{equation}
\varphi = \tfrac12\big(\varphi_{m\to f} + \varphi_{f\to m}^{-1}\big).
\end{equation}
The average cancels any bias tied to the roles of the two sections, and it is inverse-consistent to first order in $u$.

\subsection{Training by clone-warp-re-embed}
\label{subsec:cwr}
We train MIMIR without registered pairs by making the pairs ourselves. A synthetic field $D$ turns a slide $I$ into a moving slide $M(p) = I(p + D(p))$. We tile both on the same grid and embed both with UNI, so the true displacement of every token is known. Re-embedding matters, since the moving tokens are then new embeddings of resampled tissue that the tile grid cuts at different positions, and the model cannot match them to the reference tokens by identity.

\textbf{Warps and crops.} $D$ is the sum of a coarse $12\times12$ B-spline over the tissue and a finer B-spline with 0.2--0.5\,mm control spacing, shrunk until $\det J > 0.5$. We embed every slide unwarped and under three such warps. Training crops are square FOVs of log-uniform size, from 2.6\,mm to the whole tissue, and we redraw crops whose target stretches the tissue by more than 7\%, the largest anisotropy between CRC1 neighbors. We leave 15\% of the crops unwarped and swap the fixed and moving roles in half of all crops, as in symmetric inference, in which case the target is the inverse warp. A shift of the moving tiles by whole tiles mimics the translation that pre-registration leaves.

\textbf{Loss.} The loss has five terms,
\begin{multline}
\mathcal{L} = \lambda_e\, \overline{\big(\lVert u - D\rVert^2 + \epsilon^2\big)^{\gamma}}
 - \lambda_a \tfrac1N \textstyle\sum_i \log P_{i t_i} + \lambda_d\, \overline{\lVert\nabla u\rVert^2} \\
 + \lambda_f\, \overline{\big[m - \det J_u\big]_+} + \lambda_s\, \overline{\big[\max(\sigma_1 - 1, 1 - \sigma_2) - s\big]_+}.
\end{multline}
Bars average over the $96\times96$ field grid of the crop, and all fields are in the crop's normalized coordinates. $J_u = \mathbf{I} + \nabla u$ has singular values $\sigma_1 \ge \sigma_2$, and $t_i$ is the sampled fixed token nearest to $x_i + D(x_i)$. The first term is a generalized Charbonnier end-point error~\cite{sun2014flow}, and the second supervises the last cross-attention of the $N$ moving tokens with the true correspondences. The remaining terms penalize roughness and folding, and the last one limits the principal strain to $s = 7\%$, which the targets never exceed.

\textbf{Optimization and model selection.} We embed the slides once beforehand and train with Adam until the error on the synthetic validation slides stops improving. Every 1000 steps, we score the checkpoint on CRC1 as the gain in neighbor-normalized cross-correlation (NCC) over pre-registration of its one-way fields, and we keep the best checkpoint without folds and with a standard deviation of $\log\det J$ below 0.066.

Of the four seeds, two stalled early with too little displacement, which their synthetic validation error shows ($\geq$0.0025, against $\leq$0.0018). In both, every hidden unit of the decoder's residual MLP had become inactive, so the decoder returned only the averaged matches, which fall short of the true displacement. We evaluate the healthy seed with the higher CRC1 score.

\begin{table}[t]
\centering\footnotesize
\caption{Implementation details.}
\label{tab:impl}
\setlength{\tabcolsep}{3pt}
\begin{tabular}{@{}p{0.21\columnwidth}p{0.77\columnwidth}@{}}
\toprule
Pre-registration & NGF, edge parameter $\eta$ = 0.2$\times$ mean tissue gradient; translations by fast Fourier transform at every 3$^\circ$ (256\,px); best 3
refined by Nelder-Mead (512\,px), best at 1024\,px; scale $\pm$8\% ($\tanh$), area-preserving stretch $\leq$7\% \\
Tokens & 114\,\textmu m tiles $\to 224^2$\,px (0.51\,\textmu m/px); UNI patch tokens pooled per $7\times7$ quadrant; $\leq$2048
tokens per FOV \\
Positions & isotropic $[-1,1]^2$ per FOV; 64 learnable random Fourier features + 2-layer MLP \\
Matching & width 1024, 8 heads ($d_h = 128$), MLP ratio 4; (self, cross)$\times$3; $\alpha = 30$ \\
Decoder & one cross-attention block; residual MLP: LayerNorm, 1024 GELU units, linear (zero init); $\delta = 0.15$; B-spline
weights renormalized at the FOV border; 91.5\,M parameters in total \\
Inference & global pass $\leq$512 tiles; windows $45\times45$ tiles, 50\% overlap, $\geq$96 tissue tiles, $\leq$512 tiles
each; inverse by 6 fixed-point iterations \\
Warps & coarse root-mean-square (RMS) displacement log-uniform from 3\,\textmu m to max(65\,\textmu m, 2.5\% of the tissue extent); fine RMS
3--60\,\textmu m \\
Crops & 2048 tokens (512 tiles); inverse targets by fixed-point iteration to 0.01\,px; feature noise 10\% of their standard deviation \\
Loss & $\gamma = 0.45$, $\epsilon = 10^{-3}$, $m = 0.1$; $\lambda_{e,a,d,f,s} = 3, 1, 0.02, 1, 1$ \\
Training & Adam, learning rate $3\cdot10^{-4}$, batch 8, $\leq$20k steps, early stop after 7.5k; chosen step 11k of 14.5k; 7.6\,h on
one RTX 6000 Ada \\
Stack prior & $\lambda = 100$ \\
Fine-tune & MI weight 10; $512^2$\,px crops (FOV 2.6--5.7\,mm), blur $\sigma = 2$\,px, 32 bins; Adam, learning rate $10^{-4}$, 2000
steps; chosen step 1800; 7\,h on one RTX 6000 Ada \\
\bottomrule
\end{tabular}
\end{table}

\subsection{3-D reconstruction}
\label{subsec:3drec}
To reconstruct a stack, we register each pair of consecutive sections independently and symmetrically. Every section is embedded once on its own tiles for the fixed side of its links and resampled through the link's pre-registration for the moving side. We place section $k$ in the volume by chaining the links toward an anchor (reference) section $a$ in the middle of the stack, $\Phi_k = \varphi_{a-1\to a}\circ\dots\circ\varphi_{k\to k+1}$ for $k < a$, and likewise above the anchor.

\textbf{Stack shape prior.} Chaining compounds what each link does, and a small shape change that repeats from link to link builds up into a distortion of the sections far from the anchor. We therefore place the sections jointly, on a regular grid over the anchor section. Let $\Psi_k$ be the chained map from this grid into section $k$ (the inverse of $\Phi_k$), $\Psi^{A}_k$ the same chain built from the pre-registrations alone, and $V_k = L_k^{-1}(\Psi_k - \Psi^{A}_k)$ the non-affine part in the anchor frame, where $L_k$ is the linear part of $\Psi^{A}_k$. On each side of the anchor, let $k = 1, \dots, n$ count the sections outward ($V_0 = 0$) and $\Delta_k$ be the increment that the link between sections $k-1$ and $k$ measures. We solve for new $V_k$,
\begin{equation}
\min_V \textstyle\sum_k \lVert V_k - V_{k-1} - \Delta_k\rVert^2 + \lambda \sum_k \lVert \nabla^2 V_k\rVert^2 .
\end{equation}
The first term keeps neighbors registered as their link registers them. The second bounds the curvature of each section's accumulated displacement~\cite{fischer2003curvature}. Translations and, away from the grid border, affine trends have no curvature, so they pass almost unchanged, whereas local accumulated deformation is damped. By the same token, the prior does not correct a smooth, low-order drift of the whole stack, such as a z-shift or the banana effect. The solution gives $\Psi_k = \Psi^{A}_k + L_k V_k$.

The problem has a closed-form solution, which we compute with a discrete cosine transform~\cite{fischer2003curvature}. We chose $\lambda = 100$ on CRC1, where it changes the neighbor NCC by 0.0002. The prior is part of MIMIR, and we write MIMIR w/o stack prior for the plain chain of links.

\subsection{Cross-stain fine-tuning}
\label{subsec:finetune}
CWR never shows the model two differently stained sections of the same tissue, so we also fine-tune it on such pairs, again without landmarks. The public HyReCo dataset~\cite{lotz2023hyreco} provides nine blocks of human tongue with small oral tumors, each with four consecutive sections stained with H\&E, CD8, CD45RO, and Ki67, whose H\&E section was later restained with PHH3. We pre-register every slide onto the H\&E section of its block and embed it on that section's tiles, so any two slides of a block form a pair whose residual deformation is unknown. We therefore supervise with image similarity and minimize the negative mutual information (MI)~\cite{viola1997mi} between the moving crop and the fixed crop pulled back by the field, on blurred grayscale crops with Parzen-window histograms over the tissue. We add it to the CWR loss of a batch of single slides, with the same regularizers on $u$. Starting from the CWR model, we train on seven blocks and keep the checkpoint with the highest MI on the other two (0.089, against 0.083 before fine-tuning and 0.063 after pre-registration). We use no ANHIR image at any point. The fine-tuned model serves cross-stain pairs only, and all stack results use the CWR model.

\section{Evaluation}
\label{sec:evaluation}

\textbf{Kartasalo protocol.} We follow the published protocol~\cite{kartasalo2018}, in which a landmark pair $(X^{(i)}_j, Y^{(i)}_j)$ marks the same structure on sections $i$ and $i+1$. The target registration error (TRE) averages
\begin{equation}
\mathrm{TRE}^{(i)}_j = \lVert \Phi_i(X^{(i)}_j) - \Phi_{i+1}(Y^{(i)}_j) \rVert
\end{equation}
over all landmarks, and the accumulated error (ATRE) measures drift. In the prostate, $\mathrm{ATRE}_k = \lVert \sum_{i\le k} \mathrm{mean}_j (\Phi_i(X^{(i)}_j) - \Phi_{i+1}(Y^{(i)}_j)) \rVert$, averaged over $k$. Since it sums the mean displacement of every pair, dropping even one landmark shifts every later $\mathrm{ATRE}_k$, so the methods that we compare directly are scored on the same landmarks. In the liver, the ATRE is the distance of each mapped hole from a 3-D line fitted to its track.

\textbf{What pairwise metrics miss.} The TRE and the NCC score each pair of neighboring sections on its own, so neither can tell a structure that runs obliquely through the block from a misalignment. The NCC is highest when neighbors look identical, which a map can reach by pulling an oblique gland into a vertical column, and the liver holes can be tilted, so their pairwise TRE even rewards straightening (their ATRE, measured against a fitted line, allows any tilt). We therefore also measure how much each map deforms the tissue and show coronal and sagittal cuts through the volumes, planes that no section imaged, in which a straightened structure appears as a vertical column along $z$ (a pillar).

\textbf{Deformation characteristics.} We compare with VALIS~1.2~\cite{gatenbee2023valis}, run with default parameters on the sections as one ordered series, from 2\,\textmu m/px renders that it resizes internally. We sample both methods' maps on the grid of the anchor section, in the direction used for resampling, $\Psi_k = \Phi_k^{-1}$. For a map with Jacobian $J$ whose least-squares affine fit over the tissue has linear part $L$, the local anisotropy is $\sigma_1/\sigma_2$ of $L^{-1}J$. The \emph{shape change} of a link is the median anisotropy of $\Psi_{k+1}\circ\Psi_k^{-1}$ over the shared tissue, minus one, and we report its median over the links. The \emph{stack anisotropy} is the median over sections of each section's median anisotropy of $\Psi_k$, and \emph{folds} are the largest share of a section's tissue with $\det J(\Psi_k) \le 0$, without masking folded points. CRC1 has no landmarks, so there we measure the NCC of optical density between neighboring sections in the volume, at 8\,\textmu m/px over their common tissue, and report the median over the 21 pairs.

\textbf{ANHIR.} With $\hat y$ a mapped moving landmark, $y$ its fixed counterpart, and $\mathrm{diag}$ the image diagonal, the relative error is $\mathrm{rTRE} = \lVert \hat y - y\rVert/\mathrm{diag}$. MMrTRE and AMrTRE are the median and the mean, over pairs, of the per-pair median rTRE, and AMxrTRE is the mean of the per-pair maximum. Robustness is the mean share of landmarks that end up closer to their target than before registration. We compute all four with the organizers' evaluator~\cite{borovec2020anhir}.

\section{Results}
\label{sec:results}

\begin{figure*}[ht!] \centering \includegraphics[width=\textwidth]{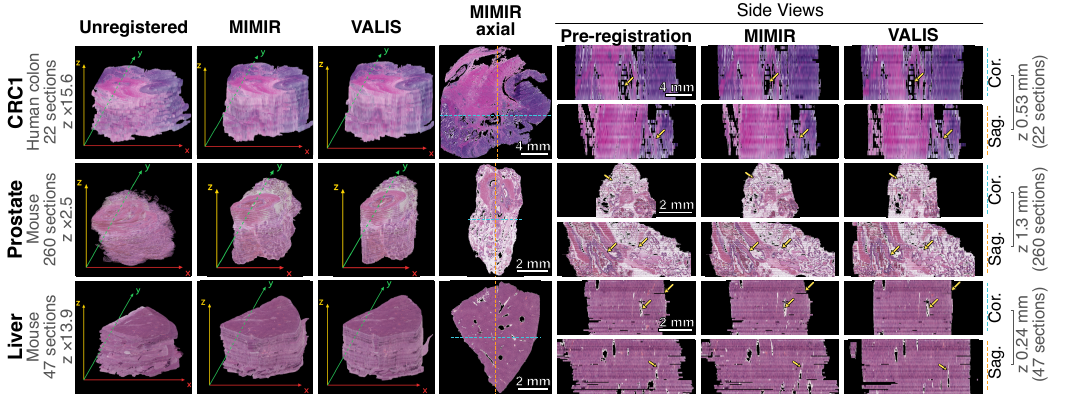}
\caption{Reconstructed serial-section stacks. Columns 1--3 show 3-D views before registration (sections at their slide coordinates), after MIMIR, and after VALIS. Column 4 shows the middle section of the MIMIR volume (axial) with the coronal (Cor., cyan) and sagittal (Sag., orange) cut planes, which pass through the middle of the volume (for CRC1, through a lumen at the tumor border). The side views show these cuts through the pre-registration volume and the two registered volumes, with arrows at the same positions in all three. Depth $z$ is stretched for display by the factor given per row. CRC1 holds every $\sim$5th section of its block, so its cuts interpolate across the gaps.}
\label{fig:volumes} \end{figure*}

\begin{figure*}[ht!] \centering \includegraphics[width=\textwidth]{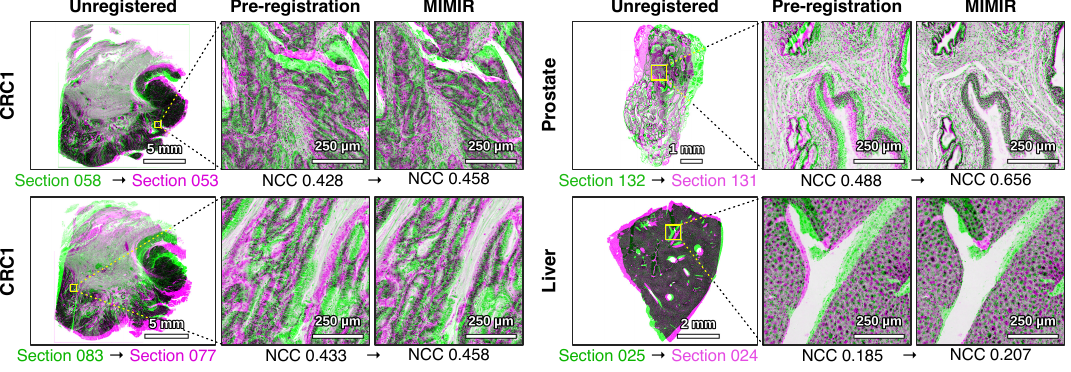}
\caption{Single links of the reconstructed stacks at cellular scale, as hematoxylin overlays of neighboring sections of CRC1 (two pairs), the prostate, and the liver (fixed section in magenta, next section in green, aligned tissue dark). Columns 1 and 4 show the whole sections before registration with the zoom window (yellow box), and the other columns a 0.75\,mm zoom after pre-registration and after MIMIR w/o stack prior. Each zoom is the window where MIMIR raises the local NCC most. Numbers give the NCC of the optical density of the two whole sections over their common tissue.}
\label{fig:stacklinks} \end{figure*}

\subsection{3-D reconstruction}
\label{subsec:res3d}
\textbf{Kartasalo stacks.} On the prostate (Table~\ref{tab:kart}), MIMIR reaches a TRE of 13.6\,\textmu m on all 1036 landmarks. This is lower than every published automatic method except VALIS, and lower than the best affine fit to the landmarks themselves (LS1, 15.5\,\textmu m). Without the stack prior, its ATRE is 107\,\textmu m, whereas the automatic methods in Table~\ref{tab:kart} drift by more than 350\,\textmu m (RVSS 352, CODA~\cite{kiemen2022coda} 365\,\textmu m). The stack prior raises the ATRE to 189\,\textmu m at the same TRE, since part of the accumulated deformation that it damps had been correcting drift. ELD~\cite{ekvall2024eld} reports its prostate errors only relative to the landmark-based reconstruction LS2~\cite{kartasalo2018} (TRE 36.8, ATRE 318.7\,\textmu m). On this relative scale, ELD drifts slightly less than MIMIR without the stack prior (ATRE 0.32 vs. 0.34, and 0.59 with the prior), but its TRE is more than twice as high (0.81 vs. 0.37). On the liver, MIMIR (62.2\,\textmu m) ranks third among the automatic methods, behind ESA and VALIS. The methods marked with an asterisk were tuned on the prostate landmarks~\cite{kartasalo2018}, whereas MIMIR was tuned on neither stack. Fig.~\ref{fig:stacklinks} shows single links at cellular scale.

\textbf{Comparison with VALIS.} Table~\ref{tab:faith} compares both methods with the same procedure. VALIS makes neighbors more alike (CRC1 NCC 0.604 vs.\ 0.514) and has the lower TRE (prostate 11.8 vs.\ 13.6\,\textmu m). However, it changes the local shape of the tissue by 15--23\% per link and folds up to 4.6\% of a section, whereas MIMIR stays within 2.2--3.7\% and folds none. On the prostate, VALIS also drifts 2.8$\times$ more (ATRE 534 vs.\ 189\,\textmu m, on the 1031 landmarks inside both methods' maps), and its sections end up more distorted (stack anisotropy 1.35 vs.\ 1.16). On the liver, VALIS has the lower TRE and ATRE (37.9/37.7 vs.\ 62.2/103.1\,\textmu m). The difference comes from 7 of the 46 pairs, whose sections are torn and on which pre-registration fails (290\,\textmu m on average) and MIMIR's bounded field cannot recover (282\,\textmu m), while VALIS reaches 73\,\textmu m. On the other 39 pairs, MIMIR lowers the error of pre-registration from 36.3 to 22.7\,\textmu m, against 31.6\,\textmu m for VALIS. Overall, MIMIR improves 246 of the 259 prostate pairs and 44 of the 46 liver pairs over pre-registration.

\textbf{Volumes.} In the coronal and sagittal cuts of MIMIR's prostate volume (Fig.~\ref{fig:volumes}), glands appear as closed, rounded lumens, and ducts and muscle bands follow continuous oblique paths. In VALIS's volume, the same structures are jagged and drawn out into vertical columns along $z$, as expected from over-registration. CRC1 keeps only every fifth section, so its cuts look streaked for both methods. Still, the lumen that they cross at the tumor border narrows and widens along $z$ in MIMIR's volume, but runs straight down as a pillar in VALIS's. The cuts are qualitative, but the shape change and folding in Table~\ref{tab:faith} measure the same difference. MIMIR still raises the NCC over pre-registration on all 21 CRC1 pairs (0.481 to 0.514) while staying close to an affine map per link.

\textbf{Accumulated distortion.} MIMIR's links change the local shape by only 2.3\% on the prostate, but part of that change repeats from link to link. Without the stack prior, sections more than 60 links from the anchor reach a median anisotropy of 1.81 (VALIS 1.38), and section 260, 129 links away, reaches 3.25 (Fig.~\ref{fig:farsection}). The prior brings these down to 1.24 and 1.34 (VALIS 1.52), and the whole stack from 1.57 to 1.16, without folds and with the CRC1 NCC unchanged.

\subsection{Cross-stain registration}
\label{subsec:rescross}
\begin{figure*}[ht!]
\centering
\includegraphics[width=\textwidth]{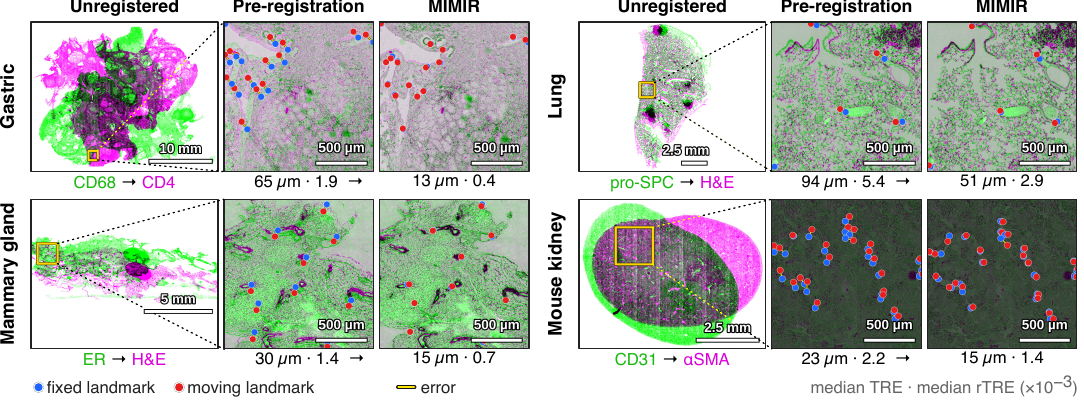}
\caption{Cross-stain registration on four ANHIR pairs, gastric (CD68\,$\rightarrow$\,CD4), mammary gland (ER\,$\rightarrow$\,H\&E), lung (pro-SPC\,$\rightarrow$\,H\&E), and mouse kidney (CD31\,$\rightarrow$\,$\alpha$SMA), as hematoxylin overlays (fixed slide in magenta, moving slide in green, aligned tissue dark). Whole slides are shown before registration with the zoom window (yellow box), and a 1.5\,mm zoom after pre-registration and after zero-shot MIMIR. Numbers give the median TRE and the median rTRE ($\times 10^{-3}$) over all landmarks of the pair. The lung pair is close to the median rTRE of the 230 pairs, and the other three are among the best.}
\label{fig:anhir}
\end{figure*}

\begin{figure}[ht!] \centering \includegraphics[width=\columnwidth]{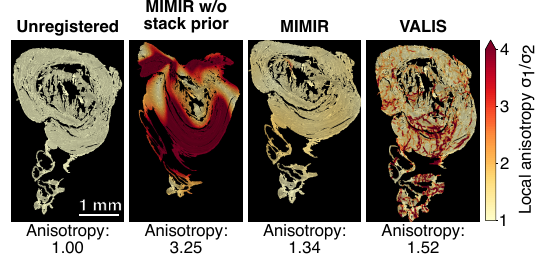}
\caption{Prostate section 260, 129 chained links from the anchor, on its slide (unregistered, its true shape) and as placed in the volume by MIMIR w/o stack prior, MIMIR, and VALIS. Colors show the local anisotropy $\sigma_1/\sigma_2$ relative to the section's affine fit (1 means no shape change), and numbers give its median over the section.}
\label{fig:farsection} \end{figure}

\textbf{Transfer to ANHIR.} Without any training or checkpoint selection on ANHIR, MIMIR lowers the MMrTRE of pre-registration from 0.0032 to 0.0024 (Table~\ref{tab:anhir}, Fig.~\ref{fig:anhir}) and improves 223 of the 230 pairs (Wilcoxon signed-rank test, p-value $< 10^{-36}$). Its mean scores (AMrTRE 0.0061, AMxrTRE 0.030) are dominated by 18 pairs, mostly mammary gland and lung lobes, on which pre-registration already fails (median rTRE $> 0.02$) and the bounded field cannot recover. Without them, the AMrTRE is 0.0031. MIMIR is ahead of TUNI, DROP, and Elastix, and behind the leading challenge entries, VALIS, and IKCG, which follow different protocols. The challenge rows are the organizers' evaluation of the submissions on the same 230 pairs~\cite{borovec2020anhir}, whose images the best entries were tuned on. VALIS's entry is the best of the configurations that its authors compared on these pairs~\cite{gatenbee2023valis}. IKCG was trained on the images of the evaluation pairs, which include both images of 122 of the 230 test pairs~\cite{wei2025ikcg}. DeepHistReg~\cite{wodzinski2021deephistreg} was trained on the images of the 230 public pairs and reports an MMrTRE of 0.0019 and an AMrTRE of 0.0047 on the 251 hidden ones, but has no result on pairs that it did not train on and is not in the table. Unlike MIMIR, both learned baselines saw ANHIR images in training.

\textbf{Cross-stain fine-tuning.} The HyReCo fine-tune lowers the MMrTRE further to 0.0022 and the AMrTRE to 0.0059. It is better than the zero-shot model on 175 of the 230 pairs (Wilcoxon signed-rank test, p-value $< 10^{-17}$, median per-pair change $-6.3\%$), most on gastric ($-22\%$) and lung-lobe pairs ($-15\%$). It is unchanged on lung lesions, breast, and mouse kidney, and worse on the five human kidney pairs ($+13\%$). ANHIR contains no tongue tissue.

\textbf{Speed.} For a pair of sections, pre-registration takes about 5\,s, UNI embedding 13--18\,s, and the MIMIR head about 1\,s. The 260-section prostate stack takes 89\,min, and the stack prior seconds. An ANHIR pair takes 71\,s (median), 61\,s of them in UNI. All timings are on one RTX 3090.

\begin{table}[ht!]\centering
\caption{ANHIR, 230 pairs with public landmarks (the challenge's training split), with rTRE values $\times10^{-3}$. Bold marks the best value per column and underline the best among the methods without ANHIR images in training or selection. The text describes the training and tuning of the other methods. Dashes mark values that were not reported.}\label{tab:anhir}
\begin{adjustbox}{max width=\columnwidth,center}
\begin{tabular}{@{}lcccc@{}}\toprule
Method & MMrTRE & AMrTRE & AMxrTRE & Robustness \\
 & $\downarrow$ & $\downarrow$ & $\downarrow$ & $\uparrow$ \\\midrule
\multicolumn{5}{@{}l}{\emph{Challenge entries~\cite{borovec2020anhir} and VALIS, with the ANHIR images available}} \\
MEVIS~\cite{lotz2019mevis} & 1.9 & 4.9 & 27 & 0.981 \\
UPENN~\cite{venet2021} & 1.9 & 2.7 & \textbf{22} & \textbf{0.988} \\
AGH~\cite{wodzinski2021multistep} & 2.0 & 4.0 & 32 & 0.971 \\
DROP & 2.8 & 33.7 & 78 & 0.890 \\
TUNI & 3.1 & 13.0 & 50 & 0.789 \\
Elastix~\cite{klein2010elastix} & 5.5 & 38.7 & 84 & 0.679 \\
VALIS~\cite{gatenbee2023valis} & \textbf{1.8} & \textbf{2.3} & 23 & \textbf{0.988} \\
\midrule
\multicolumn{5}{@{}l}{\emph{IKCG~\cite{wei2025ikcg}, trained on ANHIR images}} \\
Baseline (NCC) & 2.1 & 2.9 & -- & -- \\
IKCG & 1.9 & 2.4 & -- & -- \\
\midrule
\multicolumn{5}{@{}l}{\emph{Ours, without ANHIR images in training or selection}} \\
Pre-registration (affine) & 3.2 & 6.9 & 31 & 0.967 \\
MIMIR & 2.4 & 6.1 & \underline{30} & \underline{0.971} \\
+ cross-stain fine-tune & \underline{2.2} & \underline{5.9} & \underline{30} & \underline{0.971} \\
\bottomrule\end{tabular}
\end{adjustbox}
\end{table}

\begin{table}[ht!]
\centering\small
\caption{Kartasalo stacks in their published protocol~\cite{kartasalo2018}, with the mean TRE and ATRE (\textmu m) on observer-1 landmarks. Bold marks the best automatic method per column.}
\label{tab:kart}
\setlength{\tabcolsep}{5pt}
\begin{tabular}{@{}lcccc@{}}
\toprule
 & \multicolumn{2}{c}{Prostate (260)} & \multicolumn{2}{c}{Liver (47)} \\
\cmidrule(lr){2-3}\cmidrule(l){4-5}
Method & TRE $\downarrow$ & ATRE $\downarrow$ & TRE $\downarrow$ & ATRE $\downarrow$ \\
\midrule
\multicolumn{5}{@{}l}{\emph{Reference}} \\
LS1$^\dagger$         & 15.5 & 3.1   & 27.3 & 25.8 \\
\midrule
\multicolumn{5}{@{}l}{\emph{Published automatic methods}} \\
OPT$^\ast$            & 23.9 & 417.9 & 83.7 & 97.2 \\
SIFT$^\ast$           & 22.3 & 382.4 & 84.9 & 157.2 \\
HSR                   & 23.9 & 436.8 & 87.0 & 118.2 \\
RVSS$^\ast$           & 19.5 & 352.1 & 79.3 & 167.4 \\
ESA$^\ast$            & 15.8 & 414.6 & \textbf{46.3} & \textbf{63.7} \\
MIM$^\ast$            & 15.2 & 493.1 & 65.4 & 66.5 \\
Voloom                & 39.2 & 713.3 & 91.0 & 80.1 \\
CODA$^\P$             & 37.1 & 365.4 & -- & -- \\
VALIS$^\ddagger$      & \textbf{11.4} & -- & 53.0 & -- \\
\midrule
\multicolumn{5}{@{}l}{\emph{Ours}} \\
Pre-registration
& 27.3 & 322.7 & 74.9 & 112.2 \\
MIMIR w/o stack prior$^\S$ & 13.5 & \textbf{107.0} & 62.1 & 102.9 \\
MIMIR$^\S$            & 13.6 & 189.0 & 62.2 & 103.1 \\
\bottomrule
\end{tabular}

\vspace{2pt}
{\raggedright\footnotesize $^\dagger$Affine fit to the evaluation landmarks. $^\ast$Tuned on the prostate landmarks. $^\ddagger$Self-reported~\cite{gatenbee2023valis}, with our run in Table~\ref{tab:faith}. $^\P$Self-reported~\cite{kiemen2022coda} (source data of its Fig.~2a). $^\S$Maps sampled on the anchor grid, whereas chaining the links directly gives 13.6 / 110.1 (prostate, w/o prior). Published rows use the resolution with the lower TRE.\par}
\end{table}

\begin{table}[ht!]
\centering\small
\caption{MIMIR and VALIS (our run), evaluated identically on each method's maps (Section~\ref{sec:evaluation}), with pre-registration as their common starting point. Accuracy is the neighbor NCC for CRC1 and the mean TRE (\textmu m) for the Kartasalo stacks, on the 1031 prostate landmarks inside both methods' maps. The NCC also rises when a map straightens oblique structures (Section~\ref{sec:evaluation}). Shape is the per-link shape change (\%), stack the stack anisotropy, which is 1 for a map without non-affine distortion such as pre-registration, and folds the largest folded share of a section (\%). Bold marks the better of VALIS and MIMIR with the stack prior.}
\label{tab:faith}
\setlength{\tabcolsep}{3pt}
\begin{tabular}{@{}lccccc@{}}
\toprule
Method & Accuracy & ATRE $\downarrow$ & Shape $\downarrow$ & Stack & Folds $\downarrow$ \\
 & (NCC/TRE) & \textmu m & \% & & \% \\
\midrule
\multicolumn{6}{@{}l}{\emph{CRC1 (validation), neighbor NCC $\uparrow$}} \\
Unregistered     & 0.287 & -- & -- & -- & -- \\
Pre-registration & 0.481 & -- & 0.0 & 1.00 & 0.00 \\
VALIS            & \textbf{0.604} & -- & 15.5 & 1.19 & 1.41 \\
MIMIR            & 0.514 & -- & \textbf{3.7} & \textbf{1.11} & \textbf{0.00} \\
\quad w/o stack prior & 0.514 & -- & 3.7 & 1.11 & 0.00 \\
\midrule
\multicolumn{6}{@{}l}{\emph{Prostate, TRE (\textmu m) $\downarrow$}} \\
Pre-registration & 27.3 & 329.4 & 0.0 & 1.00 & 0.00 \\
VALIS            & \textbf{11.8} & 533.5 & 23.0 & 1.35 & 2.50 \\
MIMIR            & 13.6 & \textbf{189.2} & \textbf{2.2} & \textbf{1.16} & \textbf{0.00} \\
\quad w/o stack prior & 13.6 & 102.8 & 2.3 & 1.57 & 0.00 \\
\midrule
\multicolumn{6}{@{}l}{\emph{Liver, TRE (\textmu m) $\downarrow$}} \\
Pre-registration & 74.9 & 112.2 & 0.0 & 1.00 & 0.00 \\
VALIS            & \textbf{37.9} & \textbf{37.7} & 19.4 & 1.12 & 4.62 \\
MIMIR            & 62.2 & 103.1 & \textbf{2.9} & \textbf{1.09} & \textbf{0.00} \\
\quad w/o stack prior & 62.1 & 102.9 & 2.8 & 1.09 & 0.00 \\
\bottomrule
\end{tabular}
\end{table}

\subsection{Ablation study}
\label{sec:ablation}
We remove the components of MIMIR one at a time (Table~\ref{tab:ablation}) without training new models, and Section~\ref{subsec:res3d} covers the stack prior. The training block uses models that we trained during development, and prostate numbers are on the 1031 landmarks inside both MIMIR's and VALIS's maps.

\textbf{Inference.} One-way links lower the CRC1 NCC to 0.508 and raise the prostate TRE to 15.2\,\textmu m, but they drift less (141\,\textmu m). This lower drift does not hold for the second seed, whose one-way links drift by 528\,\textmu m with the prior and 662\,\textmu m without it, against 193 and 140\,\textmu m for its symmetric links. Without the local windows, a single global field covers the whole section, which changes the shape slightly less (stack anisotropy 1.13) but is less accurate on every test.

\textbf{Training.} The locality bias matters most, as without it the model learns almost no deformation (stack anisotropy 1.01) and stays at the level of pre-registration on CRC1 and the prostate and falls behind it on ANHIR. Unlike the stalled runs, it kept all its decoder units active, and its synthetic validation error flattened at 0.0033, so we attribute the failure to the missing bias, although we trained it only once. Sampling the training tokens freely among quadrants, instead of taking whole tiles, raises the prostate TRE from 13.5 to 16.0\,\textmu m and lowers the CRC1 NCC to 0.507.

Swapped roles and the three regularizers have small effects. Without either, the CRC1 NCC drops by 0.003 and the prostate ATRE rises to 198--223\,\textmu m, against 189 and 193\,\textmu m for the two seeds of the final recipe. These shifts exceed the spread between the final recipe's seeds, but with two or three seeds we cannot establish them statistically. Before the stack prior, the links without regularizers change the shape as little as the final recipe on the prostate but more on CRC1, whose neighbors lie further apart (3.8 vs.\ 3.4\%), where they also fold up to 0.12\% of a section (final recipe 0.03\%). We keep both components, and we did not test removing the regularizers in the cross-stain fine-tune, where they are the only constraint besides the image term.

\begin{table}[ht!]
\centering\small
\caption{Ablation. The inference block switches one component of the frozen model off, and the training block changes the recipe in one way, with the stack prior and averaged over the seeds that trained normally (number in brackets). Metrics are those of Tables~\ref{tab:kart} and~\ref{tab:faith}, with the MMrTRE for ANHIR. The stack anisotropy is 1 for a map without non-affine distortion, so it should be read together with the TRE. Bold marks the final configuration.}
\label{tab:ablation}
\setlength{\tabcolsep}{2.5pt}
\begin{adjustbox}{max width=\columnwidth,center}
\begin{tabular}{@{}lcccccc@{}}
\toprule
 & CRC1 & \multicolumn{3}{c}{Prostate} & Liver & ANHIR \\
\cmidrule(lr){2-2}\cmidrule(lr){3-5}\cmidrule(lr){6-6}\cmidrule(l){7-7}
 & NCC $\uparrow$ & TRE $\downarrow$ & ATRE $\downarrow$ & Stack & TRE $\downarrow$ & MMrTRE $\downarrow$ \\
\midrule
\multicolumn{7}{@{}l}{\emph{Inference (frozen model)}} \\
\textbf{MIMIR} & 0.514 & 13.6 & 189 & 1.16 & 62.2 & 0.0024 \\
\quad w/o stack prior & 0.514 & 13.6 & 103 & 1.57 & 62.1 & -- \\
\quad w/o symmetric links & 0.508 & 15.2 & 141 & 1.17 & 65.4 & 0.0025 \\
\quad w/o local windows & 0.490 & 14.4 & 204 & 1.13 & 64.2 & 0.0027 \\
\midrule
\multicolumn{7}{@{}l}{\emph{Training (with the stack prior, mean over seeds)}} \\
\textbf{Final recipe} (2) & 0.514 & 13.5 & 191 & 1.15 & 62.1 & 0.0024 \\
\quad w/o swapped roles (2) & 0.511 & 13.7 & 218 & 1.16 & 62.9 & 0.0024 \\
\quad w/o regularizers (3) & 0.511 & 13.4 & 204 & 1.14 & 62.2 & 0.0024 \\
\quad quadrant sampling (2) & 0.507 & 16.0 & 239 & 1.11 & 63.2 & 0.0025 \\
\quad w/o locality bias (1) & 0.481 & 27.3 & 381 & 1.01 & 85.1 & 0.0034 \\
\bottomrule
\end{tabular}
\end{adjustbox}

\vspace{2pt}
{\raggedright\footnotesize Stalled seeds were excluded, 2 of 4 for the final recipe, 1 of 3 without swapped roles, 0 of 3 without regularizers, and 2 of 4 with quadrant sampling. The model without locality bias was trained once. Dashes mark entries that do not apply.\par}
\end{table}

\section{Discussion}
\label{sec:discussion}
Serial-section reconstruction has relied on registration pipelines that optimize every pair of sections and are often tuned to each dataset~\cite{kartasalo2018}, whereas many other tasks in computational pathology now train a small head on the embeddings of a frozen FM. Our results suggest that registration can work in the same way, as a head trained once on UNI features, without registered pairs or landmarks, reconstructs both Kartasalo stacks without tuning on either and transfers to the cross-stain pairs of ANHIR.

These results rest on two design choices, the dense synthetic supervision of CWR and a decoder that bounds and smooths every field. CWR turns any single slide into a training pair with a known target, which removes the need for serial sections. The bounded, smooth fields limit how much a single link can distort the tissue, and none of the reconstructed sections folded.

The comparison with VALIS shows that registration accuracy and tissue shape have to be read together. VALIS aligns neighboring sections more closely and is the more robust choice when pre-registration fails, as on the torn liver sections. Its volumes, however, show more pronounced column-like structures where the anatomy runs obliquely, and pairwise metrics reward this, since they cannot separate oblique anatomy from misalignment. MIMIR's volumes keep these structures more coherent, which matters for analyses that follow a gland or duct through the block. We therefore suggest that serial-section reconstructions also report shape change and folding, which need no landmarks and can be computed for any stack, together with views of the planes that no section imaged.

The constraints that keep MIMIR's fields plausible also limit what it can correct. Pairs that pre-registration leaves grossly misaligned, such as the torn liver sections and 18 of the ANHIR pairs, stay misaligned, which a pre-registration that handles tears or an adaptive capture range could address. Small shape changes that repeat from link to link also accumulate far from the anchor. The stack prior bounds this accumulation at a cost in drift, and registering all sections jointly could remove the trade-off~\cite{casero2017diffusion,saalfeld2012}.

On ANHIR, MIMIR remains behind methods that were tuned or trained on the challenge images. We trained the head on H\&E slides from five sources, and low-resolution ANHIR images reach UNI upsampled. CWR makes more diverse training data cheap, since any single slide of another stain or organ can be used, which could narrow this gap. Feature extraction dominates the run time, and only the embedding of each section on its own tiles can be shared with downstream analysis, since the moving sections are resampled for each link. About a third of our training runs with the locality bias stalled, and although the synthetic validation slides detect such runs early, a more stable decoder head would make training more reliable.

\section{Conclusion}
\label{sec:conclusion}

MIMIR, a registration head on frozen UNI features, registers a pair of sections in about a second, which brings serial section registration into the FM workflow of computational pathology. Working in FM feature space makes CWR possible, and a model trained on single H\&E slides, without registered pairs or landmarks, reconstructs serial-section stacks with little shape change per link and no folding, at about 20\,s per section. It also transfers to cross-stain registration, which a short fine-tune on public cross-stain sections further improves. Together with an evaluation that looks beyond pairwise metrics, we hope that this helps make 3-D reconstruction from serial sections a routine step of computational pathology.

\section*{Acknowledgment}
\label{sec:acknowledgment}
The authors thank L. Rodríguez, S. Rueda, and the Histopathology Unit of CNIO for technical support. The authors used Claude Opus 5.5 (Anthropic) and GPT-6.3 Astra (OpenAI) to write and optimize the code for the method, edit the wording and organization of the text in all sections, and to verify the manuscript against the formatting guidelines of the journal. The authors reviewed every change and take full responsibility for the content of the article.


\section*{References}

\end{document}